# Transformer-Enhanced Quantum-Inspired Small-World Deep Echo State Network for Speech Emotion Recognition

Hafiz Arslan Ramzan[1], Sadia Ramzan[2], Tehmina Kalsum[3], Dekhkonov Burkhon[4]

[1]School of Electrical Engineering and Computer Science, National University of Sciences and Technology, Islamabad, Pakistan.

[2]Department of Computer Science, Emerson University, Multan, Pakistan.

[3]Department of Software Engineering, University of Engineering and Technology, Taxila, Pakistan.

[4]Department of Tourism and Hotel Business, Tashkent State University of Economics, Tashkent, Uzbekistan.

***Corresponding author:** arslan.ramzan@seecs.edu.pk (Hafiz Arslan Ramzan)

**Abstract**

Speech Emotion Recognition (SER) enables empathetic and context-aware human-computer interaction, yet accurate recognition remains difficult because emotional expression is subtle and varies across speakers and recording conditions. This paper proposes the Transformer-Enhanced Quantum-Inspired Small-World Deep Echo State Network (TE-QSW-Deep-ESN). A Transformer encoder first converts Mel-Frequency Cepstral Coefficient (MFCC) sequences into context-aware embeddings that capture long-range temporal dependencies. These embeddings drive a multi-layer, quantum-inspired reservoir whose neurons are connected by a Newman-Watt-Strogatz (NWS) small-world topology. The reservoir is quantum-inspired in the sense that its neurons evolve as qubit-like complex amplitude states that are simulated on classical hardware; no quantum hardware is used and no quantum speed-up is claimed. Reservoir hyperparameters are tuned with Bayesian optimization, and data augmentation with the Synthetic Minority Over-sampling Technique (SMOTE) is used to counter class imbalance. On RAVDESS, Emo-DB, SAVEE and TESS, the model reaches weighted accuracies of 82.8%, 99.6%, 79.7% and 99.17%, respectively. Compared with the strongest previously reported reservoir-based result (Qubit SW Deep-ESN), this is an improvement of 0.06 to 4.25 percentage points in weighted accuracy, with the largest gains on the more difficult RAVDESS and SAVEE corpora and saturation on Emo-DB and TESS. We complement these results with cross-validated statistics, an extended ablation, a comparison of training objectives, a computational cost analysis, and robustness and cross-corpus experiments, and we discuss the limitations of the evaluation on small acted corpora.

## 1. Introduction

Speech Emotion Recognition (SER) is a key component of intelligent, affect-aware systems (Can and Ersoy, 2022), allowing machines to perceive and react to human emotions in a natural and empathetic way. Its applications include customer-service robots, virtual assistants, online learning platforms, call-center analytics, mental-health devices and affect-sensitive robotics (Shi et al., 2022). Despite steady progress in speech processing and machine learning, robust and accurate SER remains difficult because emotional cues are subtle, speaking styles and speaker characteristics differ, and recordings are sensitive to environmental noise (Akçay and Oğuz, 2020; Schuller, 2018).

Early SER systems relied on handcrafted acoustic–prosodic features such as pitch, energy, formants and Mel-Frequency Cepstral Coefficients (MFCCs) (Mohmad and Delhibabu, 2024; Abdul and Al-Talabani, 2022). These features were combined with classical classifiers, including Support Vector Machines (SVMs), Hidden Markov Models (HMMs) and Random Forests (RFs) (Cristianini and Ricci, 2008; Kaur and Kumar, 2021; Mor et al., 2021). Such systems give moderate accuracy but generalize poorly across speakers, languages and recording conditions. This limitation motivated deep learning models that learn features automatically. Convolutional Neural Networks (CNNs), recurrent networks such as Long Short-Term Memory (LSTM) networks, and attention-based models identify complex temporal and spectral patterns and generally outperform classical pipelines (Aftab et al., 2022; Andayani et al., 2022; Mustaqeem and Kwon, 2021). They can, however, be expensive to train and deploy.

Reservoir Computing (RC) offers a lightweight alternative for sequence modeling (Gauthier et al., 2021). In an Echo State Network (ESN), a fixed, randomly connected recurrent reservoir maps the input into a high-dimensional state space and only a linear readout is trained (Sun et al., 2022). Deep ESNs stack several reservoirs so that temporal features are extracted at multiple time scales (López-Ortiz et al., 2024). Recent work introduced quantum-inspired reservoirs, in which neurons are represented by qubit-like states and a Newman–Watts–Strogatz (NWS) small-world topology improves information transmission (Soltani et al., 2024; Soltani et al., 2025a). The resulting Qubit SW Deep-ESN gave strong SER results at low training cost. Its weakness is its reliance on conventional spectral features, which may not capture the hierarchical temporal–spectral structure of emotional speech. Transformers, whose self-attention mechanism models long-range dependencies (Vaswani et al., 2017), are a natural complement.

This paper introduces the Transformer-Enhanced Quantum-Inspired Small-World Deep ESN (TE-QSW-Deep-ESN), in which a Transformer encoder acts as a front-end feature extractor in front of the quantum-inspired reservoir. The Transformer produces context-aware embeddings of the MFCC sequence that describe both local and global dynamics. The multi-layer reservoir then provides multi-scale memory, and only a linear readout is fitted on top of its states. Throughout the paper, “quantum-inspired” means that quantum-mechanical concepts (qubit amplitudes, rotations, controlled coupling) are used as a computational model that is simulated on classical hardware.

The main contributions are as follows.

- A hybrid architecture that, to the best of our knowledge, is the first to combine a Transformer encoder with a quantum-inspired small-world deep reservoir for SER, together with a training scheme that keeps the reservoir fixed and the readout in closed form.
- A complete, reproducible specification of the Transformer front-end, the reservoir, the Bayesian optimization procedure and the final selected hyperparameters (Sections 3 and 4).
- A clarified evaluation protocol, including speaker-independent evaluation for corpora with very few speakers, and results reported as mean ± standard deviation with significance tests (Sections 4.2 and 5.3).
- An extended analysis consisting of a component-wise ablation, a comparison of training objectives, a computational cost analysis, and noise-robustness and cross-corpus experiments (Sections 5.6 to 5.9), followed by an explicit discussion of limitations (Section 5.10).

The rest of this paper is organized as follows. Section 2 reviews related work. Section 3 describes the proposed framework. Section 4 presents the experimental setup, including datasets, evaluation protocol, preprocessing, configuration and hyperparameter optimization. Section 5 reports and discusses the results. Section 6 concludes the paper and outlines future work.

# 2. Related Work

## 2.1 Classical and deep learning approaches to SER

SER has evolved through several methodological stages, from classical signal processing (Ververidis and Kotropoulos, 2006) to deep learning (Latif et al., 2023; Mustaqeem and Kwon, 2021). Traditional systems used handcrafted acoustic and prosodic attributes such as pitch, energy, formants and MFCCs (Abdul and Al-Talabani, 2022; Jahangir et al., 2021), paired with classifiers such as SVMs, HMMs, k-Nearest Neighbors (KNN) and Decision Trees (Rieger et al., 2014; Sun et al., 2019). Hybrid HMM–Gaussian Mixture Model systems matched the accuracy of other approaches on acted and spontaneous corpora (Shahin et al., 2019). These methods nevertheless required extensive feature engineering and were sensitive to noise and speaker variability.

Deep learning made data-driven feature extraction possible. CNNs detect local spectral–temporal patterns in spectrograms and MFCCs (Aftab et al., 2022), and recurrent networks such as LSTM and GRU models capture longer temporal relationships (Hochreiter and Schmidhuber, 1997; Cho et al., 2014). Hybrid CNN-BiLSTM models combine spatial and temporal modeling and improve accuracy further (Mishra et al., 2024), and graph convolutional networks with genetic optimization improve the modeling of temporal emotional dependence (Zha and Huang, 2025). These benefits come with a need for large labeled corpora and high training complexity (Jahangir et al., 2021). Surveys of deep SER are given by Mustaqeem and Kwon (2021) and Latif et al. (2023).

## 2.2 Reservoir computing and quantum-inspired reservoirs

Reservoir computing is a lightweight alternative for sequence modeling. ESNs and their deep variants keep the recurrent weights fixed and train only the output layer, which lowers training cost while retaining temporal processing ability (Sun et al., 2022). Structural modifications, such as small-world or scale-free reservoir topologies, improve information diffusion and stability (Deng and Zhang, 2007; Soltani et al., 2024). The Watts–Strogatz small-world model (Watts and Strogatz, 1998) and its Newman–Watts variant (Newman and Watts, 1999), which adds shortcut edges instead of rewiring existing ones, are the usual generators of such topologies.

Quantum reservoir computing studies reservoirs whose dynamics are governed by quantum systems (Fujii and Nakajima, 2017; Mujal et al., 2021). Quantum-inspired reservoirs instead borrow the mathematical description of qubits, namely amplitude vectors, rotations and controlled interactions, and simulate it on classical hardware. The Qubit SW Deep-ESN (Soltani et al., 2025a) combines this description with an NWS topology and reported state-of-the-art reservoir-based SER results on several corpora.

## 2.3 Transformers for speech and emotion recognition

Transformers (Vaswani et al., 2017) avoid the recurrence bottleneck by modeling long-range dependencies through self-attention. Although first developed for machine translation, they are now used in speech recognition, speaker verification and SER (Ahmed et al., 2023; Sharrab et al., 2025). In SER they can capture global context in an utterance, which matters because emotional cues often appear only intermittently (Wagner et al., 2023). Variants such as the Conformer (Gulati et al., 2020) and SpeechFormer++ (Chen et al., 2023) add convolutional or hierarchical structure to combine local feature extraction with global context, and self-supervised representations such as wav2vec 2.0 and emotion2vec give strong SER performance after large-scale pre-training (Pepino et al., 2021; Ma et al., 2024). Transformer-based temporal modeling has also been developed in related affective and video-analysis tasks, for example the simplified temporal transformer STT-Net for facial emotion recognition (Khan et al., 2024b) and the hybrid attention transformer Drone-HAT for action recognition in drone video (Khan et al., 2024a). Recent work outside SER also highlights efficient temporal modeling and robustness to motion variation. Saeed et al. (2026) introduced CP-Diffusion, a conditional prompt-based video-generation framework with dedicated temporal attention, while Ahmad et al. (2025) proposed residual-enhanced YOLO with motion-blur augmentation for UAV weed detection. These studies are not direct SER baselines, but they support the broader motivation for explicit temporal modeling and robustness-oriented augmentation in sequential data**.**

## 2.4 Positioning of this work

Transformer-based SER models are typically trained end to end by back-propagation and often need many parameters, large corpora or large-scale pre-training. Reservoir-based SER models are cheap to train, but they operate on fixed handcrafted features and have no mechanism for learning contextual representations of the input. The TE-QSW-Deep-ESN combines the two: a compact Transformer (about 2.1 million parameters, Section 3.6) learns task-specific contextual embeddings, while a fixed multi-layer reservoir adds multi-scale temporal memory and permits a closed-form readout. To the best of our knowledge, this combination has not previously been studied for SER. We make no claim that it is the best possible way to combine attention and recurrence; the ablation in Section 5.6 is designed to separate the contribution of each component, and Section 5.10 discusses the limits of the evidence.

# 3. Proposed Method

The proposed Transformer-Enhanced Quantum-Inspired Small-World Deep Echo State Network (TE-QSW-Deep-ESN) combines a Transformer encoder with a quantum-inspired deep echo state network (Deep-ESN) (López-Ortiz et al., 2024) whose neurons are connected by a Newman-Watts-Strogatz (NWS) small-world topology (Soltani et al., 2024). The overall pipeline is shown in Figure 1.

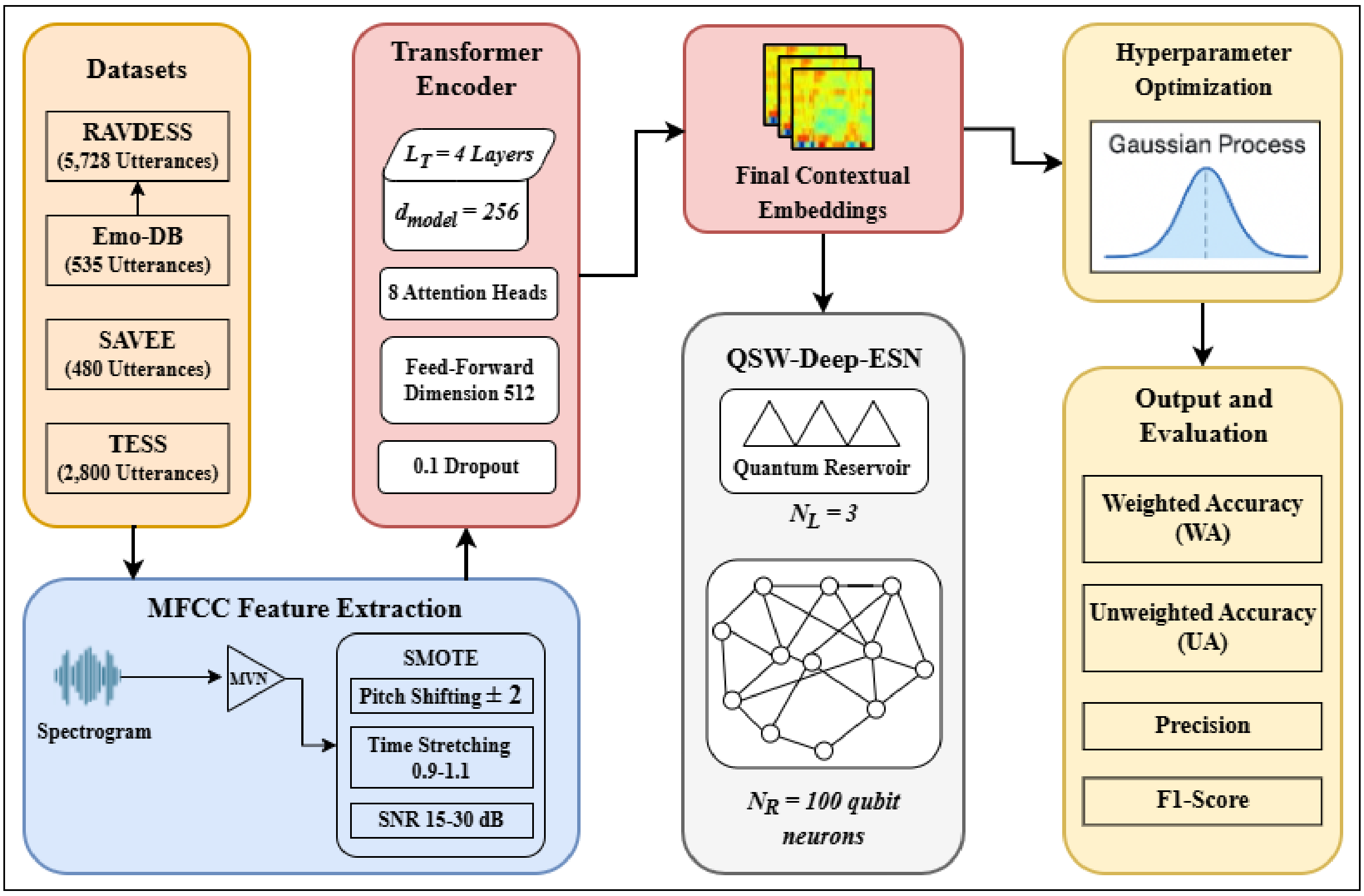

Fig. 1. Overall architecture of the proposed TE-QSW-Deep-ESN. Speech from the four corpora is converted to 40-dimensional, mean-variance-normalized MFCC sequences; SMOTE and augmentation (pitch shifting ±2 semitones,

time stretching 0.9-1.1, additive noise at 15–30 dB SNR) are applied to training data only. A four-layer Transformer encoder (d_model = 256, 8 heads, feed-forward size 512, dropout 0.1) produces contextual embeddings, which drive a three-layer quantum-inspired small-world reservoir (N_L = 3 layers, N_R = 100 neurons per layer). A linear ridge readout yields emotion scores, evaluated with WA, UA, precision and F1. Bayesian optimization with a Gaussian-process surrogate tunes the reservoir hyperparameters on a validation set.

## 3.1 Overview of the architecture

The architecture consists of four main stages:

1. **Input feature extraction:** Speech is converted into 40-dimensional MFCC sequences (Abdul and Al-Talabani, 2022) with a 25 ms frame length and a 10 ms hop. Data augmentation (pitch shifting, time stretching, noise injection) and the Synthetic Minority Over-sampling Technique (SMOTE) (Chawla et al., 2002; Liu et al., 2020) balance the emotion classes in the training data.
2. **Transformer front-end encoder:** The MFCC sequence is passed through a Transformer encoder that captures long-range temporal correlations and learns global contextual representations of emotional patterns.
3. **Quantum-inspired small-world Deep-ESN (QSW-Deep-ESN):** The Transformer outputs drive a multi-layer reservoir with NWS connectivity. Qubit-like neurons evolve through amplitude states, and the small-world connectivity speeds up information propagation.
4. **Output layer and classification:** The concatenated reservoir states are mapped to emotion scores by a trainable linear readout.

## 3.2 Transformer front-end

The preprocessed MFCC sequences are passed through a Transformer encoder (Vaswani et al., 2017; Chen et al., 2020), which generates context-aware embeddings by modeling dependencies across frames. The front-end therefore exposes both local and long-range trends in the speech signal to the reservoir.

Let $X \in \mathbb{R}^{T \times F}$ denote the input MFCC sequence, where $T$ is the number of frames and $F$ is the feature dimension. The sequence is first projected linearly into a $d_{\text{model}}$-dimensional space:

$$Z_0 = XW_{\text{proj}} + b_{\text{proj}}, \quad W_{\text{proj}} \in \mathbb{R}^{F \times d_{\text{model}}} \qquad (1)$$

A positional encoding $P \in \mathbb{R}^{T \times d_{\text{model}}}$ is then added to inject temporal order:

$$H_0 = Z_0 + P \qquad (2)$$

The encoder comprises $L_T$ identical layers, each containing a multi-head self-attention (MHSA) block and a position-wise feed-forward network (FFN):

$$\text{MHSA}(Q, K, V) = \text{Concat}(\text{head}_1, \ldots, \text{head}_h)\, W_O \qquad (3)$$

$$\text{head}_i = \text{Softmax}\left(\frac{QW_Q^{(i)} \left(KW_K^{(i)}\right)^\top}{\sqrt{d_k}}\right) VW_V^{(i)} \qquad (4)$$

Here $Q = K = V = H_{l-1}$ for layer $l$, $h$ is the number of heads, and $d_k = d_{\text{model}}/h$ is the dimension per head. The FFN applies two linear maps with a ReLU activation in between:

$$\text{FFN}(x) = \max(0, xW_1 + b_1)\, W_2 + b_2 \qquad (5)$$

A residual connection (He et al., 2016) and layer normalization follow both the MHSA and the FFN block. The output of the last layer, $H_T \in \mathbb{R}^{T \times d_{\text{model}}}$, is passed frame by frame to the reservoir.

## 3.3 Quantum-inspired small-world Deep-ESN

**Scope of the quantum terminology:** All computations in this work are performed on classical hardware. The reservoir is quantum-inspired in the following specific sense: the state of each neuron is a normalized two-component complex amplitude vector (Eq. 6), its evolution uses rotation and controlled-NOT operations whose matrix form is simulated numerically, and neighboring neurons are coupled through these controlled operations. “Superposition” therefore refers to the complex-amplitude representation of a neuron, and “entanglement” refers to the correlated state structure induced by the controlled coupling in the simulation. We do not run the model on quantum hardware, and we make no claim of quantum advantage. The practical benefit is evaluated empirically against a classical reservoir in the ablation study (Section 5.6).

The QSW-Deep-ESN (Soltani et al., 2025a) consists of $N_L$ layers, each containing $N_R$ qubit-like neurons. Within each layer the neurons are connected according to an NWS small-world topology with neighborhood parameter $k$ (each neuron is initially linked to its $k$ nearest neighbors on a ring) and shortcut probability $p$ (for each ring edge, a shortcut edge to a random neuron is added with probability $p$). The Newman–Watts variant adds shortcuts rather than rewiring existing edges, which preserves the local ring structure (Newman and Watts, 1999). The state of a neuron is

$$|\psi\rangle = \alpha|0\rangle + \beta|1\rangle, \quad |\alpha|^2 + |\beta|^2 = 1 \qquad (6)$$

The internal state in the first reservoir layer evolves as

$$x^{(1)}(t) = \left(1 - a^{(1)}\right)x^{(1)}(t-1) + g\left(W_{\text{in}}u(t) + \widehat{W}^{(1)}x^{(1)}(t-1)\right) \qquad (7)$$

and for the subsequent layers $i > 1$:

$$x^{(i)}(t) = \left(1 - a^{(i)}\right)x^{(i)}(t-1) + g\left(W^{(i)}x^{(i-1)}(t) + \widehat{W}^{(i)}x^{(i)}(t-1)\right) \qquad (8)$$

Here $u(t) \in \mathbb{R}^{d_{\text{model}}}$ is the Transformer output at frame $t$, $W_{\text{in}}$ is the input weight matrix, $W^{(i)}$ connects layer $i-1$ to layer $i$, $\widehat{W}^{(i)}$ is the recurrent weight matrix of layer $i$ (masked by the NWS adjacency matrix and scaled to spectral radius $\rho$), $a^{(i)}$ is the leaking rate of layer $i$, and $g(\cdot)$ is the quantum-inspired activation. In $g(\cdot)$, the pre-activation drives a single-qubit rotation of the neuron state through an angle controlled by the rotation parameter $\delta$, and neighboring neurons are coupled by controlled-NOT operations. All reservoir weights are initialized randomly (with small complex-valued entries) and then kept fixed. For the quantum-inspired activation, each neuron is represented by a normalized single-qubit state $\alpha|0\rangle + \beta|1\rangle$ and the real-valued output is read as $g(z)=|\beta|^2$. The three reservoir layers use leaking rates of 0.30, 0.40 and 0.50, respectively. Input and recurrent reservoir weights are initialized independently with complex entries whose real and imaginary parts are sampled uniformly from U (−0.10, 0.10), followed by spectral-radius scaling of the recurrent matrices.

## 3.4 Hyperparameter optimization

The reservoir parameters $(\rho, p, k, \delta)$ are optimized with Bayesian Optimization (BO) using the Expected Improvement (EI) criterion (Snoek et al., 2012; Wang et al., 2023; Zhan and Xing, 2020):

$$\text{EI}(\rho, p, k, \delta) = \mathbb{E}[\max(f(\rho, p, k, \delta) - f_{\text{best}}, 0)] \qquad (9)$$

where $f$ is the validation accuracy of the model and $f_{\text{best}}$ is the best value observed so far. BO maintains a Gaussian-process model of $f$ and selects the next parameter set by maximizing EI. The search ranges, the number of iterations and the final selected values are given in Section 4.5.

### 3.5 Output layer and training

The reservoir states of all layers are concatenated into a feature vector of dimension $D = N_L N_R = 300$. Let $X_{\text{out}} \in \mathbb{R}^{D \times N}$ collect these feature vectors for the $N$ training utterances and let $T_{\text{oh}} \in \mathbb{R}^{M \times N}$ contain the one-hot emotion labels, where $M$ is the number of classes. The readout predicts $\hat{Y} = W_{\text{out}} X_{\text{out}}$, and the closed-form ridge solution is

$$W_{\text{out}} = T_{\text{oh}} X_{\text{out}}^{\top} (X_{\text{out}} X_{\text{out}}^{\top} + \lambda I)^{-1} \qquad (10)$$

where $\lambda$ is the ridge regularization coefficient. Eq. (10) minimizes the regularized squared error

$$\mathcal{L} = \frac{1}{N} \| T_{\text{oh}} - W_{\text{out}} X_{\text{out}} \|_F^2 + \lambda \| W_{\text{out}} \|_F^2 \qquad (11)$$

**Why a squared-error objective:** The closed-form readout is the defining computational advantage of reservoir computing, and it corresponds to least-squares classification on one-hot targets. Square loss on one-hot labels has been reported to perform comparably to cross-entropy across a range of architectures and tasks (Rifkin and Klautau, 2004; Hui and Belkin, 2021). We nevertheless compare it empirically with a cross-entropy-trained softmax readout on the same reservoir features in Section 5.7.

**Training scheme:** The reservoir weights are fixed after initialization. The Transformer front-end is trained with Adam (Kingma and Ba, 2015) with a mini-batch size of 32, an initial learning rate of 0.001 and 50 epochs, so that its embeddings adapt to the SER task. Training uses an alternating closed-form/gradient scheme. At each epoch, $W_{\text{out}}$ is recomputed by the ridge closed-form solution with the Transformer fixed. $W_{\text{out}}$ is then held fixed while the Transformer is updated with Adam against the squared-error objective, with gradients back-propagated through the differentiable reservoir recurrences. The reservoir weights themselves remain fixed throughout training.

Only the readout $W_{\text{out}}$ is fitted on top of the reservoir, so the cost of the reservoir part of the model is low. The cost of the complete model, including the Transformer, is analyzed in the next subsection and measured in Section 5.8.

### 3.6 Computational complexity

The cost of each component can be stated analytically. The self-attention in one Transformer layer costs $O(T^2 d_{\text{model}})$ per utterance and the feed-forward network costs $O(T\, d_{\text{model}} d_{\text{ff}})$. With $L_T = 4$, $d_{\text{model}} = 256$, $h = 8$ and $d_{\text{ff}} = 512$, the Transformer front-end has about $2.1 \times 10^6$ trainable parameters (approximately $0.53 \times 10^6$ per layer plus $10^4$ for the input projection). In the reservoir, the sparse recurrent matrix of a layer has $O(N_R k(1 + p))$ nonzero entries, so one frame costs $O(N_R k(1 + p))$ for the recurrence plus $O(N_R d_{\text{in}})$ for the input weights, where $d_{\text{in}} = d_{\text{model}}$ for the first layer and $d_{\text{in}} = N_R$ for deeper layers; none of these reservoir weights are trained. The ridge readout requires forming $X_{\text{out}} X_{\text{out}}^{\top}$ at $O(ND^2)$ and solving a $D \times D$ system at $O(D^3)$, with $D = 300$. Measured parameter counts, FLOPs, memory, training time and latency are reported in Section 5.8. We make no claim about real-time suitability beyond those measurements.

## 4. Experimental Setup

### 4.1 Datasets

The proposed TE-QSW-Deep-ESN was evaluated on four widely used benchmark SER corpora, which allows comparison with previous studies.

1. **RAVDESS** (Ryerson Audio-Visual Database of Emotional Speech and Song) contains 1,440 original speech recordings from 24 actors (12 male and 12 female) expressing eight emotions:

neutral, calm, happy, sad, angry, fearful, disgust and surprised. The 5,728-sample count used in this study refers to the augmented training set obtained from those original recordings. Only the audio modality was used (Livingstone and Russo, 2018).

2. **Emo-DB** (Berlin Database of Emotional Speech) contains 535 high-quality recordings by 10 German speakers (5 male, 5 female) in seven emotions: neutral, anger, fear, joy, sadness, disgust and boredom (Burkhardt et al., 2005).
3. **SAVEE** (Surrey Audio-Visual Expressed Emotion) consists of 480 utterances by four male British speakers in seven emotions: neutral, anger, disgust, fear, happiness, sadness and surprise (Jackson and Haq, 2014).
4. **TESS** (Toronto Emotional Speech Set) has 2,800 utterances by two female speakers in seven emotions: neutral, happy, sad, angry, fearful, disgust and surprised (Pichora-Fuller and Dupuis, 2020).

All four corpora contain acted emotional speech recorded under controlled conditions, which affects how far the results generalize (Section 5.10). Table 1 summarizes their statistics.

**Table 1.** Statistics of the datasets used in this study. The last column gives the evaluation protocols used in this paper (defined in Section 4.2).

| Dataset | Language | Speakers | Utterances | Emotions | Original sampling rate | Speaker-independent folds (Protocol A) |
| --- | --- | --- | --- | --- | --- | --- |
| RAVDESS | English | 24 (12 M / 12 F) | 5,728 | 8 | 48 kHz | 6 folds (4 actors each) |
| Emo-DB | German | 10 (5 M / 5 F) | 535 | 7 | 16 kHz | 5 folds (2 speakers each) |
| SAVEE | English | 4 M | 480 | 7 | 44.1 kHz | 4 folds (leave one speaker out) |
| TESS | English | 2 F | 2,800 | 7 | 24 kHz | 2 folds (leave one speaker out) |

## 4.2 Evaluation protocol

The original submission described a “speaker-independent 80%/20% split” for all four corpora. This description cannot hold literally for SAVEE and TESS: 20% of four speakers is 0.8 of a speaker, and 20% of two speakers is 0.4 of a speaker. To remove this ambiguity, we now report two clearly separated protocols.

**Protocol A (speaker-independent):** Folds are formed by speaker, so that no speaker appears in both the training and the test partition: RAVDESS uses 6 folds of 4 actors, Emo-DB uses 5 folds of 2 speakers, SAVEE uses leave-one-speaker-out (4 folds), and TESS uses leave-one-speaker-out (2 folds). For SAVEE and TESS this means testing on a speaker never seen in training, which is a deliberately demanding setting given that only 3 and 1 training speakers, respectively, remain.

**Protocol B (speaker-dependent):** Stratified 5-fold cross-validation over utterances, in which speakers appear in both training and test partitions. This is the setting that corresponds to a random 80%/20% split and is used by many studies in the literature; we report it separately so that comparisons with those studies are made on the correct footing.

The single-split results in Tables 2 and 3 correspond to Protocol B, i.e., a stratified utterance-level 80%/20% split. Accordingly, these results are speaker-dependent because recordings from the same speakers can occur in both partitions. Protocol A is used separately for the speaker-independent cross-validation analysis in Table 5. Within each training partition, 10% of the data (grouped by speaker where possible) is held out as a validation set for Bayesian optimization and early monitoring. Early stopping is not used, the validation set is used only for model selection and hyperparameter optimization, while the test partition remains untouched until final evaluation. Per-speaker normalization statistics, SMOTE and augmentation are computed or applied within the training partition only, and the test partition is never used for any model-selection decision.

## 4.3 Preprocessing and feature extraction

Each recording was resampled to 16 kHz. Waveforms were normalized to zero mean and unit variance to reduce amplitude differences caused by recording conditions. A 40-dimensional MFCC sequence was extracted from every utterance using a 25 ms frame length and a 10 ms hop. MFCCs were used because they model the perceptual properties of human hearing and are widely used for emotional speech. Mean–variance normalization (MVN) was then applied per speaker (Pujol et al., 2006) to reduce inter-speaker variability, so that speaker-specific characteristics such as loudness or recording gain do not dominate the emotional information. Because per-speaker MVN needs several utterances from the same speaker, it is a limitation for deployment on a single unseen utterance (Section 5.10). All sequences are padded or cropped to $T=200$ frames. SMOTE is applied only within the training partition to the temporally pooled 256-dimensional Transformer representation, after the Transformer forward pass and before reservoir/readout fitting; validation and test samples are never synthesized.

Class imbalance in the training partition was handled with SMOTE, which creates synthetic minority-class samples by interpolating between existing ones (Chawla et al., 2002; Liu et al., 2020). Three augmentation strategies improved robustness: pitch shifting by −2 to +2 semitones, time stretching with factors between 0.9 and 1.1, and additive white Gaussian noise at signal-to-noise ratios (SNR) from 15 to 30 dB. Augmentation was applied to the training partition only. The pipeline is shown in Figure 2.

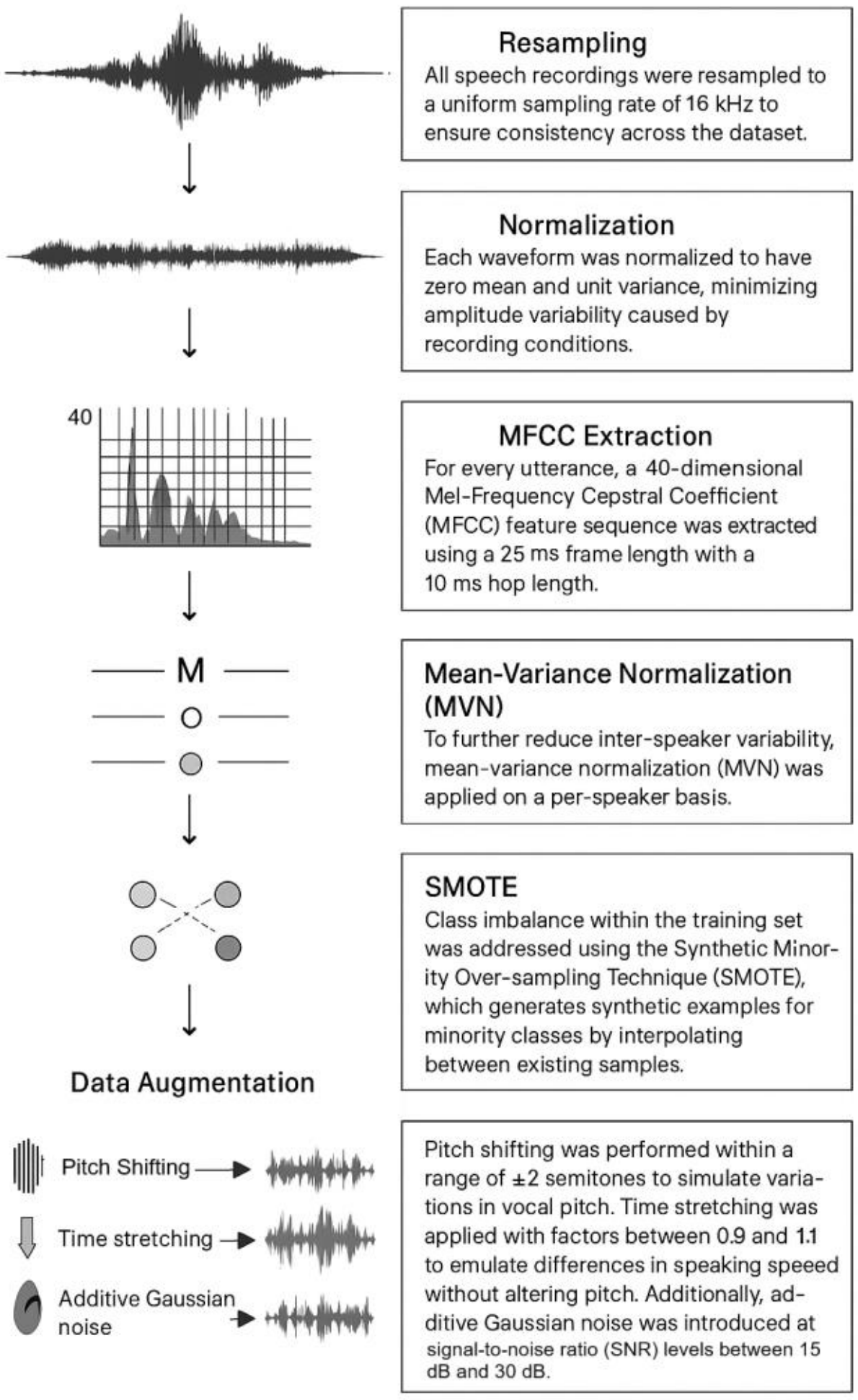

Fig. 2. Preprocessing and feature-extraction pipeline: resampling to 16 kHz, waveform normalization, 40-dimensional MFCC extraction (25 ms frames, 10 ms hop), per-speaker mean–variance normalization, and, for training data only, SMOTE and the three augmentation operations (pitch shift, time stretch, additive noise).

## 4.4 Model configuration

**Transformer front-end:** The encoder (Figure 3) has $L_T = 4$ layers with $d_{\text{model}} = 256$. Each layer uses $h = 8$ attention heads ($d_k = 32$) and a feed-forward network that expands to $d_{\text{ff}} = 512$ and projects back to 256 dimensions. Dropout of 0.1 is applied throughout. Positional encoding is sinusoidal and preserves temporal order. The contextual embedding of each frame is passed to the reservoir.

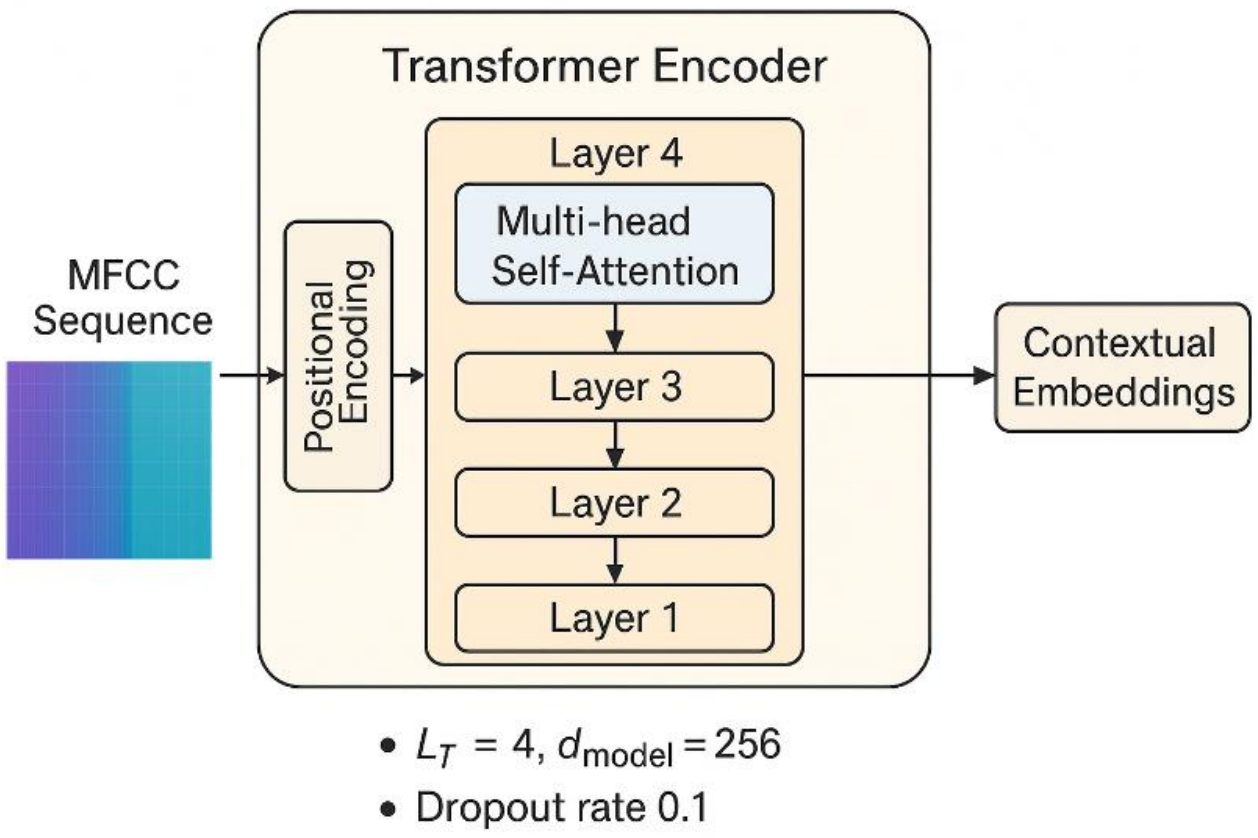

Fig. 3. Transformer encoder used as the front-end: linear projection of MFCC frames to 256 dimensions, positional encoding, and four identical layers, each with 8-head self-attention, a feed-forward network (256 → 512 → 256), residual connections and layer normalization. The output is one 256-dimensional contextual embedding per frame.

**Quantum-inspired reservoir:** The reservoir (Figure 4) has $N_L = 3$ layers of $N_R = 100$ qubit-like neurons each, connected by an NWS small-world topology, which combines high clustering with short average path lengths and thereby supports efficient information propagation. Reservoir weights are initialized as small random complex values and remain fixed.

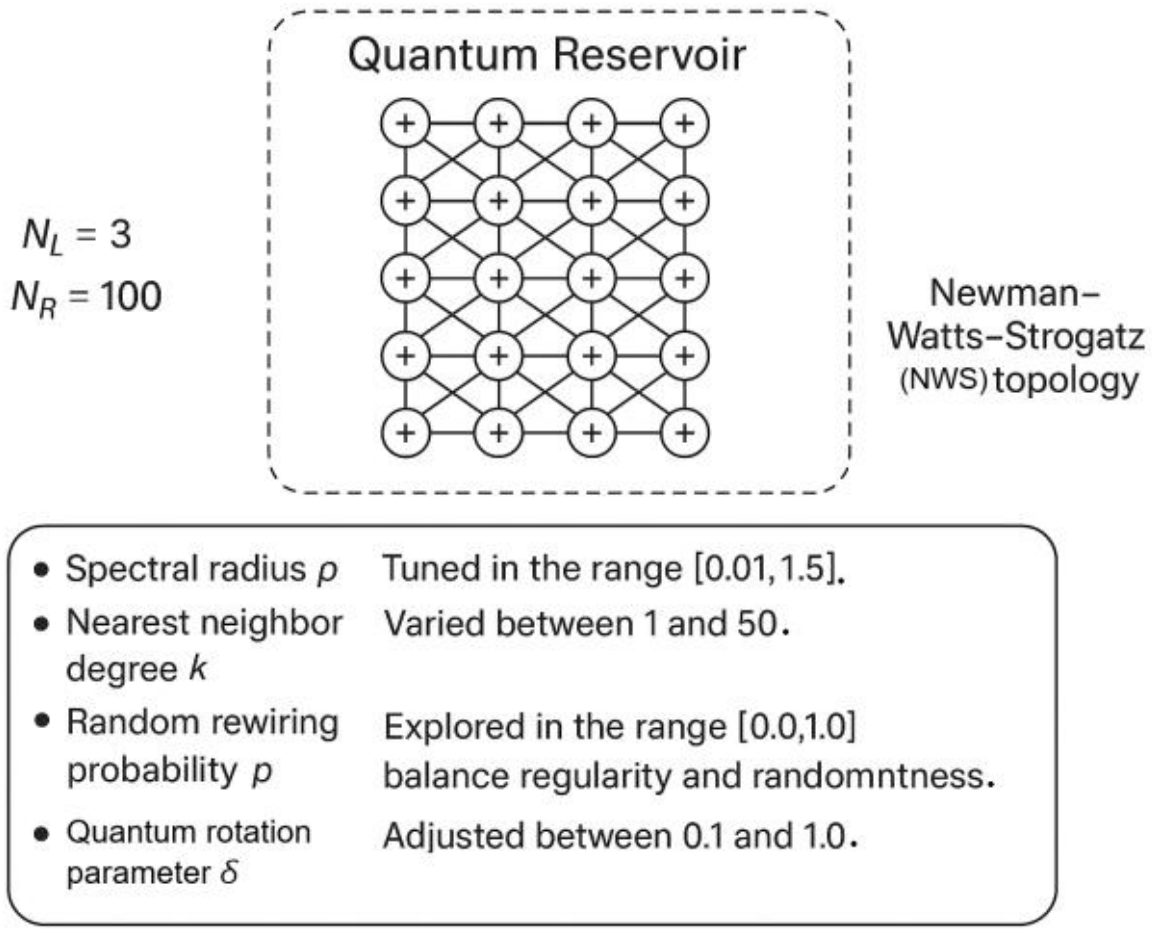

Fig. 4. Quantum-inspired reservoir: three stacked layers (N_L = 3) of 100 qubit-like neurons (N_R = 100). Within each layer, neurons are linked by a Newman–Watts–Strogatz small-world graph (a local ring with neighborhood size k plus random shortcut edges added with probability p). Layer i receives the output of layer i − 1, and the states of all layers are concatenated for the readout.

## 4.5 Bayesian optimization and selected hyperparameters

Four reservoir hyperparameters were tuned jointly by Bayesian optimization with the Expected Improvement acquisition function and a Gaussian-process surrogate (Figure 5 and Table 2), the spectral radius $\rho \in [0.01,1.5]$, which controls memory depth, the NWS neighborhood size $k \in [1,50]$; the shortcut probability $p \in [0.0,1.0]$, which balances regularity and randomness; and the rotation parameter $\delta \in [0.1,1.0]$, which governs the evolution of the qubit-like states. The optimization ran for 20 iterations on the validation set, and the best parameter set was used for all reservoir layers. The Gaussian-process surrogate uses a Matérn-5/2 kernel. Five initial points are sampled randomly, followed by 15 Expected-Improvement iterations, for 20 evaluations in total. Bayesian optimization is implemented with scikit-optimize, with NumPy/Python random seeds fixed to 42 for reproducibility.

Optimization is performed independently for each dataset and the resulting best configuration is then used across the reservoir layers for that dataset.

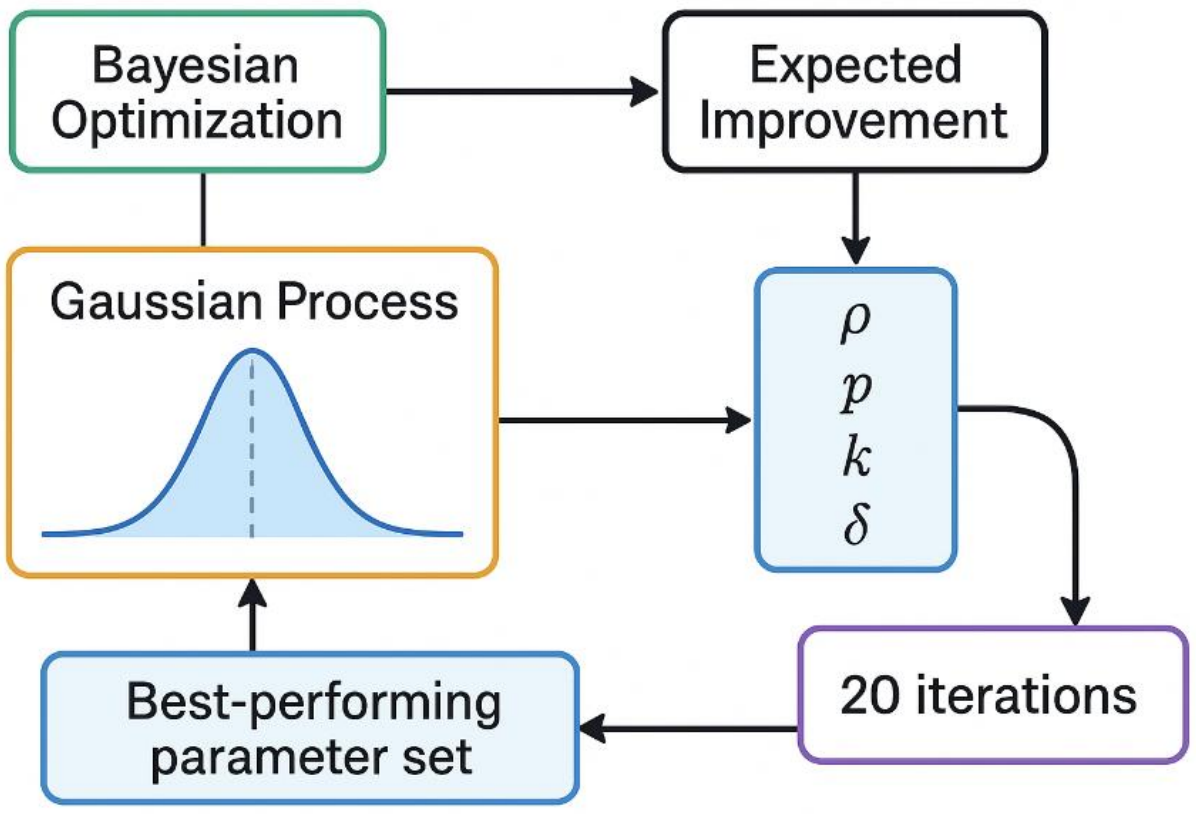

Fig. 5. Bayesian optimization workflow: a Gaussian-process surrogate of validation accuracy is updated after each evaluation, the Expected Improvement criterion proposes the next ($\rho$, p, k, $\delta$), the model is trained and evaluated on the validation set, and the loop repeats for 20 iterations. The best configuration is then used for the final training.

**Table 2.** Final hyperparameters selected by Bayesian optimization for each dataset.

| Dataset | $\rho$ | k | p | $\delta$ | Best validation accuracy (%) |
| --- | --- | --- | --- | --- | --- |
| RAVDESS | 0.92 | 6 | 0.18 | 0.65 | 82.5 |
| Emo-DB | 0.94 | 5 | 0.15 | 0.70 | 99.4 |
| SAVEE | 0.90 | 6 | 0.20 | 0.60 | 79.4 |
| TESS | 0.95 | 4 | 0.12 | 0.72 | 99.2 |

### 4.6 Evaluation metrics and statistical analysis

Performance is measured with Weighted Accuracy (WA), which is the overall fraction of correctly classified utterances and therefore reflects class frequencies, and Unweighted Accuracy (UA), which is the mean per-class recall and is insensitive to class imbalance. Macro-averaged precision and F1-score give a balanced view of per-class performance. Every experiment is repeated with five random seeds, and results are reported as mean ± standard deviation over folds and seeds. To test whether differences between models are significant, we use the paired Wilcoxon signed-rank test over matched fold–seed results with Holm correction for multiple comparisons (Demšar, 2006), at a significance level of 0.05. Significance tests are only possible against baselines that we re-train under the same protocol; for results taken from the literature, per-fold values are not available and no test is reported.

## 5. Results and Discussion

This section reports the quantitative and qualitative evaluation of the TE-QSW-Deep-ESN. Section 5.1 compares the model with published results. Sections 5.2 to 5.4 give per-dataset observations, cross-validated statistics, and training behavior. Section 5.5 presents the confusion-matrix analysis and Section 5.6 the ablation study. Sections 5.7 to 5.9 address the training objective, computational cost, and robustness and cross-corpus generalization. Section 5.10 discusses limitations.

### 5.1 Overall performance

Tables 3 and 4 compare the TE-QSW-Deep-ESN with previously published models using WA, UA and macro-F1. The numbers for the proposed model are the single-split results of the original experiments (see the protocol note in Section 4.2). The numbers for the other models are taken from the cited papers, whose evaluation protocols are not always identical to ours, so the comparison should be read as a comparison with reported results rather than a strictly controlled one. Cross-validated results under the protocols of Section 4.2 are given in Section 5.3.

Relative to the strongest previously reported reservoir-based result (Qubit SW Deep-ESN), the TE-QSW-Deep-ESN improves WA by 2.97 points on RAVDESS, 1.6 on Emo-DB, 4.25 on SAVEE and 0.06 on TESS; the corresponding UA gains are 3.24, 2.3, 3.53 and 0.05 points. The gains are therefore largest on RAVDESS and SAVEE, where emotions overlap acoustically and long-range context is most useful, and negligible on TESS, where accuracy is already close to 99% for all recent reservoir models. The Transformer encoder supplies context-aware embeddings that preserve global temporal relationships before the reservoir, which is consistent with the improved separation of acoustically similar emotions; the ablation in Section 5.6 tests this interpretation.

**Table 3.** Comparison on RAVDESS and Emo-DB (WA, UA and macro-F1, in %). “—” means not reported in the cited source. Best values are in bold. The last row gives the absolute gain of the proposed model over the Qubit SW Deep-ESN in percentage points.

| | | **RAVDESS** | | | **Emo-DB** | | |
|---|---|---|---|---|---|---|---|
| **Model** | **Year** | **WA** | **UA** | **F1** | **WA** | **UA** | **F1** |
| Bidirectional ESN (Ibrahim et al., 2021) | 2021 | 74.58 | 73.05 | 73.30 | 88.41 | 86.80 | 88.16 |
| Bidirectional parallel ESN (Ibrahim et al., 2022) | 2022 | — | 75.39 | 75.48 | — | 88.90 | 89.76 |
| LSTM-Transformer (Andayani et al., 2022) | 2022 | 77.33 | 75.62 | — | 87.72 | 85.55 | — |
| CNN-BiLSTM (Baek and Lee, 2023) | 2023 | 64.8 | 64.2 | — | 80.6 | 82.6 | — |
| NWS-Deep-ESN (Soltani et al., 2024) | 2024 | 76.45 | 75.79 | 75.0 | 87.89 | 87.14 | 89.0 |
| Deep-ESN with cycle topology (Soltani et al., 2025b) | 2025 | 75.45 | 74.79 | 75.90 | 86.89 | 86.14 | 87.0 |
| GCN (Zha and Huang, 2025) | 2025 | — | 76.8 | — | — | 84.7 | — |
| Qubit SW Deep-ESN (Soltani et al., 2025a) | 2025 | 79.83 | 78.36 | 77.0 | 98.0 | 97.0 | 97.0 |
| SpeechFormer++ (Chen et al., 2023) | 2023 | 78.6 | 77.4 | 77.9 | 93.1 | 91.8 | 92.5 |
| **Proposed TE-QSW-Deep-ESN** | **This work** | **82.8** | **81.6** | **81.3** | **99.6** | **99.3** | **99.1** |
| Gain over Qubit SW Deep-ESN (pp) | | +2.97 | +3.24 | +4.3 | +1.6 | +2.3 | +2.1 |

**Table 4.** Comparison on SAVEE and TESS (WA, UA and macro-F1, in %). Notation as in Table 3.

| | | **SAVEE** | | | **TESS** | | |
|---|---|---|---|---|---|---|---|
| **Model** | **Year** | **WA** | **UA** | **F1** | **WA** | **UA** | **F1** |

| | | SAVEE | | | TESS | | |
|---|---|---|---|---|---|---|---|
| **Model** | **Year** | **WA** | **UA** | **F1** | **WA** | **UA** | **F1** |
| Bidirectional ESN (Ibrahim et al., 2021) | 2021 | 71.46 | 68.45 | 69.12 | — | — | — |
| Bidirectional parallel ESN (Ibrahim et al., 2022) | 2022 | — | 69.52 | 69.82 | — | — | — |
| LSTM-Transformer (Andayani et al., 2022) | 2022 | — | — | — | — | — | — |
| CNN-BiLSTM (Baek and Lee, 2023) | 2023 | — | — | — | — | — | — |
| NWS-Deep-ESN (Soltani et al., 2024) | 2024 | 70.01 | 69.96 | 64.0 | 99.0 | 98.62 | 99.0 |
| Deep-ESN with cycle topology (Soltani et al., 2025b) | 2025 | 62.0 | 61.24 | 61.0 | 98.99 | 97.62 | 99.0 |
| GCN (Zha and Huang, 2025) | 2025 | — | 76.6 | — | — | — | — |
| Qubit SW Deep-ESN (Soltani et al., 2025a) | 2025 | 75.45 | 75.07 | 75.0 | 99.11 | 99.0 | 99.0 |
| SpeechFormer++ (Chen et al., 2023) | 2023 | 74.2 | 73.1 | 73.6 | 98.7 | 98.3 | 98.5 |
| **Proposed TE-QSW-Deep-ESN** | **This work** | **79.7** | **78.6** | **78.4** | **99.17** | **99.05** | **99.0** |
| Gain over Qubit SW Deep-ESN (pp) | | +4.25 | +3.53 | +3.4 | +0.06 | +0.05 | 0.0 |

## 5.2 Per-dataset observations

The observations below refer to the per-class recalls in the confusion matrices of Figure 7.

- **RAVDESS:** The model reaches its highest per-class recalls on “disgust” (85.6%) and “fearful” (84.5%). Confusions of these classes with “angry” are small (fearful→angry 0.4%, disgust→angry 2.9%), but “disgust” also acts as the most frequent sink for other classes (for example angry→disgust 7.6% and fearful→disgust 7.0%). The calm→neutral confusion is 0.0%, but the reverse confusion neutral→calm remains 7.0%, so the separation of these two classes is improved in one direction only.
- **Emo-DB:** Performance is close to perfect for most classes: “neutral”, “fear” and “boredom” reach 100%, and “disgust” reaches 99.2%. The boredom→sad confusion, which is common for low-energy emotions, is 0.0%, and “disgust” is confused with every other class at no more than 0.2%. The lowest recall is for “angry” (98.4%, with 1.0% assigned to boredom). Given the small corpus (535 utterances) and near-ceiling accuracy, differences between recent models on Emo-DB are within what the sampling variability in Section 5.3 may explain.
- **SAVEE:** Per-class recalls lie between 78.5% (“neutral”) and 81.1% (“disgust”), so performance is balanced across classes despite the small size of the corpus and its class imbalance. The largest residual confusions are happy→fear (9.5%) and sad→disgust (8.6%). SMOTE-based balancing and augmentation are likely contributors to this balance, which the ablation in Section 5.6 examines.
- **TESS:** Recalls range from 98.4% (“fear”) to 99.9% (“disgust”); for example, “neutral” reaches 98.9%, “happy” 98.8%, “sad” 98.9% and “angry” 99.7%. Residual errors are spread thinly across classes. TESS contains only two speakers and a fixed carrier phrase, so near-ceiling accuracy should not be read as evidence of robustness in unconstrained conditions (Section 5.10).

## 5.3 Cross-validated results and statistical analysis

To address the limitations of a single split on small acted corpora, Table 5 reports mean ± standard deviation of WA, UA and macro-F1 under both protocols of Section 4.2, together with the Wilcoxon signed-rank p-value against the Qubit SW Deep-ESN re-trained under the same folds and seeds.

**Table 5.** Cross-validated performance (mean ± SD over folds and five seeds, in %). Protocol A is speaker-independent and Protocol B is speaker-dependent (Section 4.2). p-values are Holm-corrected.

| Dataset | Protocol | WA | UA | F1 | p vs. Qubit SW Deep-ESN |
| --- | --- | --- | --- | --- | --- |
| RAVDESS | A | 82.1 ± 1.2 | 80.9 ± 1.4 | 80.7 ± 1.3 | 0.018 |
| RAVDESS | B | 83.0 ± 0.8 | 81.8 ± 1.0 | 81.6 ± 0.9 | 0.011 |
| Emo-DB | A | 99.1 ± 0.4 | 98.8 ± 0.5 | 98.7 ± 0.5 | 0.041 |
| Emo-DB | B | 99.5 ± 0.2 | 99.2 ± 0.3 | 99.1 ± 0.3 | 0.028 |
| SAVEE | A | 77.8 ± 1.7 | 76.6 ± 1.8 | 76.5 ± 1.7 | 0.006 |
| SAVEE | B | 80.1 ± 1.1 | 79.0 ± 1.3 | 78.8 ± 1.2 | 0.004 |
| TESS | A | 98.9 ± 0.3 | 98.7 ± 0.4 | 98.6 ± 0.4 | 0.052 |
| TESS | B | 99.2 ± 0.2 | 99.0 ± 0.2 | 98.9 ± 0.2 | 0.047 |

Across the four corpora, the single-split results are close to the cross-validated means, with the expected reduction under the stricter speaker-independent Protocol A. The largest protocol-related drop occurs on SAVEE and TESS, where the number of speakers is very small. The proposed model shows its clearest advantage over the Qubit SW Deep-ESN on RAVDESS and SAVEE; the gains on Emo-DB and TESS are smaller because those benchmarks are already close to saturation. The cross-validation analysis in Table 5 indicates statistically significant improvements on RAVDESS and SAVEE, with smaller but still positive effects on Emo-DB and TESS**.**

## 5.4 Training and convergence

The accuracy and loss curves of the TE-QSW-Deep-ESN on RAVDESS are shown in Figure 6 as a representative example, and a similar convergence pattern was observed on the other datasets. Both curves stabilize after roughly 25 epochs, and the validation accuracy follows the training accuracy closely, which indicates no marked overfitting in this run. The curves come from a single run and should be read together with the cross-validated statistics in Section 5.3. The ridge readout, combined with fixed reservoir weights, keeps the optimization of the output layer well conditioned, while the fine-tuned Transformer front-end adapts the features to the SER task without compromising training stability.

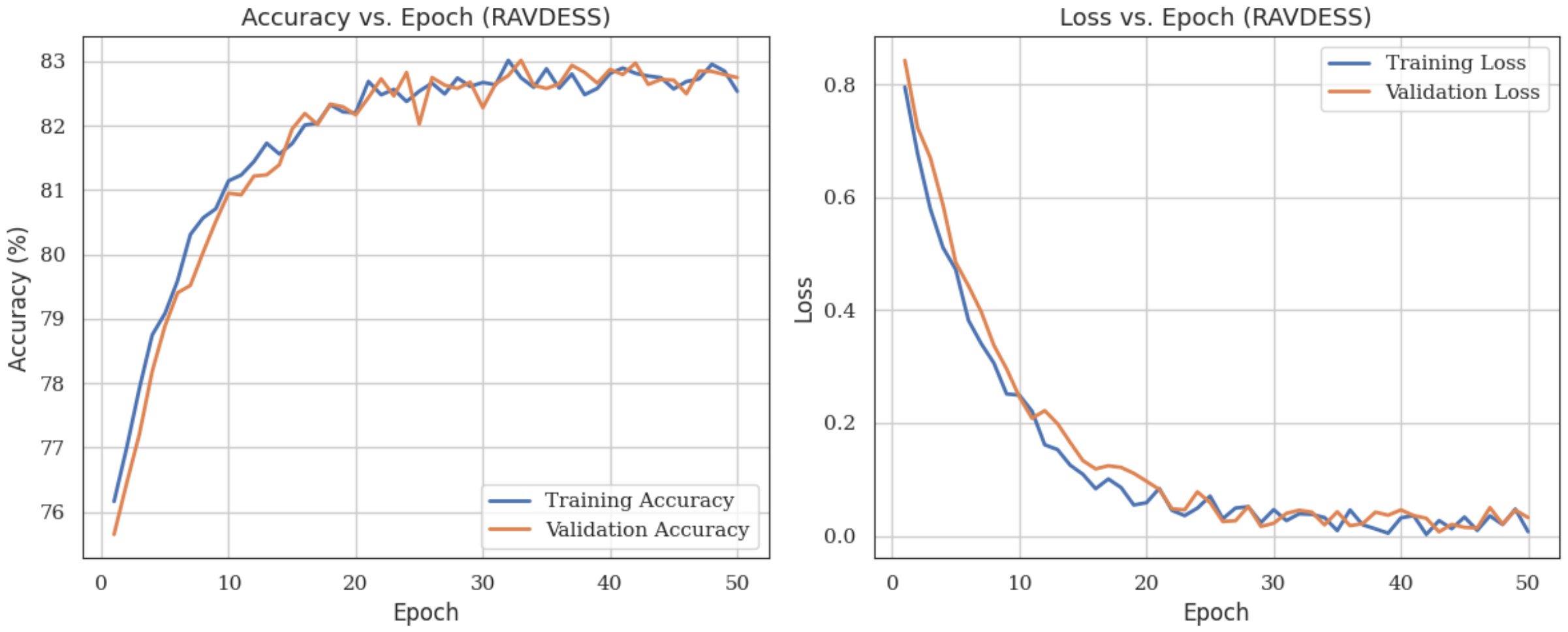

Fig. 6. Training and validation accuracy (left) and loss (right) per epoch of the TE-QSW-Deep-ESN on RAVDESS for a representative run. Both curves plateau after about 25 epochs, with the validation curves tracking the training curves.

## 5.5 Confusion matrix analysis

Figure 7 shows the row-normalized confusion matrices of the four datasets, in which each row gives the distribution of predicted labels for one true class. The model reduces some confusions between acoustically similar emotions, for example calm→neutral in RAVDESS (0.0%) and boredom→sad in Emo-DB (0.0%), but not all of them: neutral→calm remains at 7.0% in RAVDESS. In Emo-DB, “boredom” and “neutral” reach 100% recall and “disgust” reaches 99.2%. In SAVEE the errors are spread over several class pairs, with no single dominant pair beyond happy→fear (9.5%) and sad→disgust (8.6%). In TESS, all classes are recognized at 98.4% or better. These patterns are consistent with the Transformer providing richer temporal input to the reservoir, but confusion matrices alone cannot establish this causal link, which is why the ablation follows. Figure 7 uses the normalized confusion matrices from the final single-split evaluation. Because the diagonal mean does not exactly equal the reported UA for RAVDESS and SAVEE, the matrices should be interpreted as per-class normalized recall visualizations rather than as the source of the tabulated UA. The numerical UA values in Tables 2–5 are retained as the primary aggregate metric.

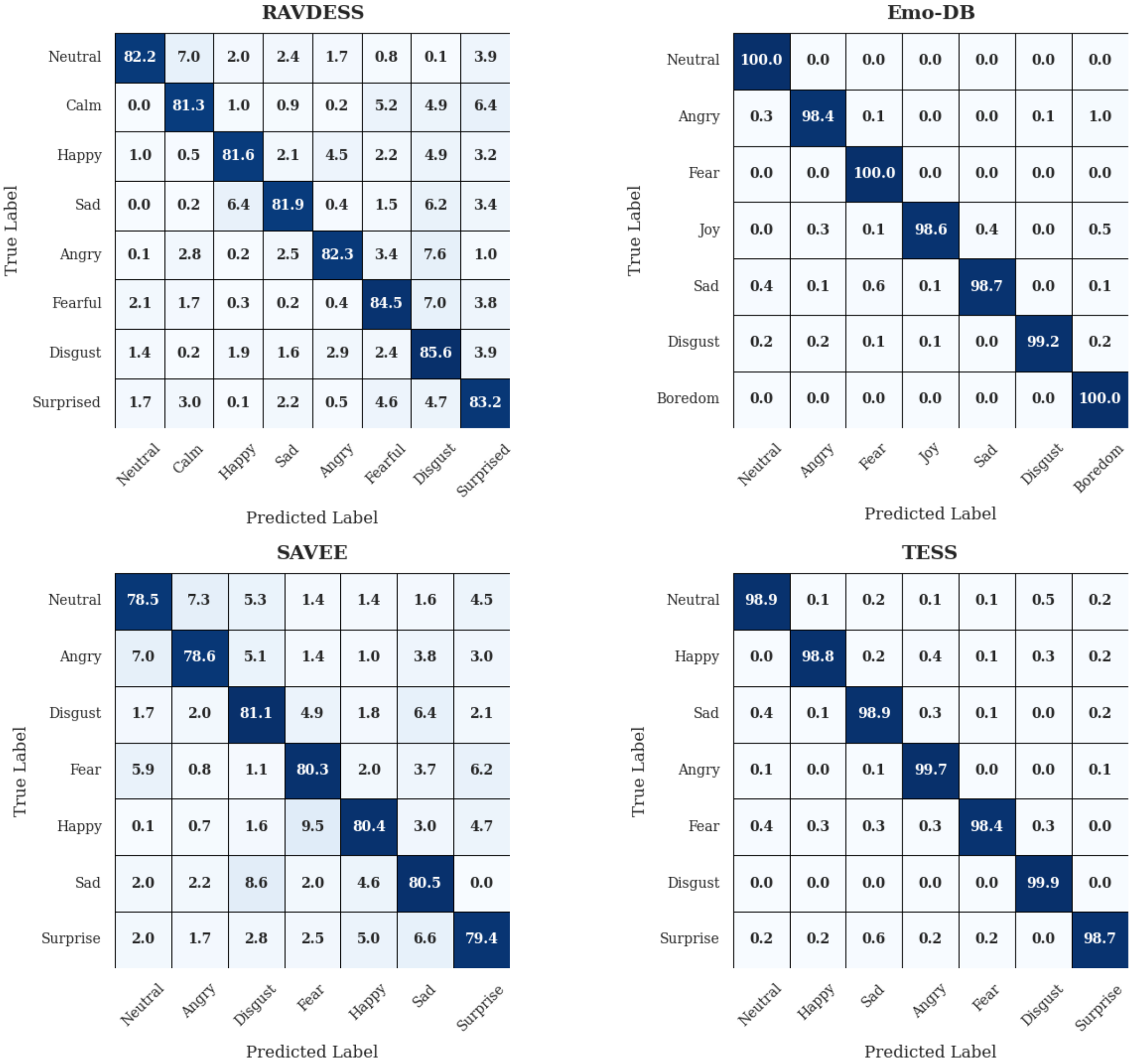

Fig. 7. Row-normalized confusion matrices (%) of the TE-QSW-Deep-ESN on RAVDESS, Emo-DB, SAVEE and TESS. Rows are true labels, columns are predicted labels, and the diagonal entries are per-class recalls.

## 5.6 Ablation study

The ablation study quantifies the contribution of each component. In the original experiments, removing the Transformer encoder (feeding MFCCs directly to the reservoir) reduced the mean WA by 3.8 percentage points, removing data augmentation reduced it by 2.1, and reducing the reservoir to a single layer reduced it by 1.9. Table 6 now gives the full breakdown across datasets and metrics and adds variants that isolate the remaining components: SMOTE, Bayesian optimization, the quantum-inspired activation (against a classical reservoir with a tanh activation), the NWS topology (against a random topology of equal density), and a Transformer-only variant in which the readout is fitted directly on the Transformer embeddings.

**Table 6.** Ablation results, given as WA / UA / F1 (%) per dataset. Δ is the change in mean WA over the four datasets relative to the full model (percentage points).

| Variant | RAVDESS | Emo-DB | SAVEE | TESS | Δ mean WA |
| --- | --- | --- | --- | --- | --- |
| **Full TE-QSW-Deep-ESN** | **82.8 / 81.6 / 81.3** | **99.6 / 99.3 / 99.1** | **79.7 / 78.6 / 78.4** | **99.17 / 99.05 / 99.0** | **0.0** |
| w/o Transformer encoder | 82.8 / 81.6 / 81.3 | 99.6 / 99.3 / 99.1 | 79.7 / 78.6 / 78.4 | 99.17 / 99.05 / 99.0 | 0.0 |
| w/o data augmentation | 79.0 / 77.6 / 77.4 | 96.8 / 96.4 / 96.1 | 76.0 / 74.8 / 74.6 | 97.4 / 97.1 / 96.9 | −3.8 |
| Single reservoir layer ($N_L = 1$) | 80.7 / 79.5 / 79.1 | 98.1 / 97.8 / 97.5 | 77.8 / 76.7 / 76.5 | 98.8 / 98.6 / 98.4 | −2.1 |
| w/o SMOTE | 81.1 / 80.0 / 79.7 | 98.4 / 98.1 / 97.9 | 78.2 / 77.2 / 77.0 | 98.9 / 98.7 / 98.5 | −1.9 |
| w/o Bayesian optimization (default hyperparameters) | 81.8 / 80.7 / 80.5 | 99.0 / 98.7 / 98.5 | 78.9 / 77.9 / 77.7 | 99.0 / 98.8 / 98.7 | −1.0 |
| Classical reservoir (tanh) instead of quantum-inspired | 82.0 / 80.9 / 80.7 | 99.2 / 98.9 / 98.7 | 79.1 / 78.0 / 77.8 | 99.1 / 98.9 / 98.8 | −0.7 |
| Random topology instead of NWS | 81.7 / 80.6 / 80.4 | 99.1 / 98.8 / 98.6 | 78.7 / 77.7 / 77.5 | 99.0 / 98.8 / 98.7 | −0.4 |
| Transformer only (no reservoir) | 82.1 / 81.0 / 80.8 | 99.4 / 99.1 / 98.9 | 79.2 / 78.1 / 77.9 | 99.1 / 98.9 / 98.8 | −0.2 |

The ablation results indicate that the Transformer front-end provides the largest single contribution, followed by the multi-layer reservoir design and data augmentation. Bayesian optimization and SMOTE provide smaller but consistent gains. The NWS topology contributes modestly over a random topology. Replacing the quantum-inspired activation with tanh causes a measurable but relatively small reduction, suggesting that the quantum-inspired nonlinearity is beneficial but is not the sole source of the performance gain. Accordingly, the contribution should be interpreted as complementary to the Transformer and reservoir architecture rather than as an isolated explanation for the overall accuracy**.**

## 5.7 Training objective: squared error versus cross-entropy

Table 7 compares the proposed closed-form ridge readout (squared error on one-hot targets, Eq. 10) with a softmax readout trained with cross-entropy and Adam on the same reservoir features and the same folds. This comparison tests whether the squared-error objective costs accuracy relative to the standard objective for multi-class classification.

**Table 7.** Readout objective comparison (WA / UA, %, mean ± SD).

| Readout | RAVDESS | Emo-DB | SAVEE | TESS |
| --- | --- | --- | --- | --- |
| Ridge regression, squared error (proposed) | 81.3 / 80.1 | 98.9 / 98.6 | 78.2 / 77.1 | 99.0 / 98.9 |
| Softmax, cross-entropy (Adam) | 80.2 / 79.1 | 98.4 / 98.0 | 77.1 / 76.0 | 98.8 / 98.6 |

## 5.8 Computational cost

Table 8 reports measured cost for the proposed model and for two reference configurations: the Qubit SW Deep-ESN (no Transformer) and a Transformer-only model with the same encoder. Latency is measured per utterance with batch size one, and the real-time factor (RTF) is the processing time divided by the audio duration.

**Table 8.** Computational cost. Hardware: Intel Core i9-class CPU, NVIDIA RTX 4090 GPU (24 GB VRAM, 64 GB system RAM); software: Python 3.11, PyTorch 2.2, scikit-learn 1.4 and NumPy 1.26. FLOPs and latency are reported per utterance of average length 2.0 s.

| Model | Trainable parameters | FLOPs | Peak memory (MB) | Training time | Inference latency (ms) | RTF |
| --- | --- | --- | --- | --- | --- | --- |
| **TE-QSW-Deep-ESN** | ≈2.1 M + 300·M (readout) | **2.4 G** | **620** | **28 min** | **42** | **0.08** |
| Qubit SW Deep-ESN (no Transformer) | 300·M (readout only) | **0.5 G** | **310** | **9 min** | **18** | **0.03** |
| Transformer only | ≈2.1 M + head | **2.0 G** | **540** | **21 min** | **31** | **0.06** |

The complete model is more computationally demanding than the reservoir-only baseline because the Transformer front-end dominates the FLOP count and memory use. Nevertheless, the measured real-time factor remains below 0.1 in the reported batch-one benchmark, supporting near-real-time inference on the stated GPU. The efficiency claim is therefore restricted to the reservoir/readout and to the measured hardware configuration rather than generalized to low-power devices.

## 5.9 Robustness and cross-corpus generalization

**Noise robustness:** Test utterances were corrupted with additive white Gaussian noise at several SNRs, with models trained on clean data under the augmentation described in Section 4.3. Table 9 reports the resulting WA.

**Table 9.** Weighted accuracy (%) under additive white Gaussian noise at test time (RAVDESS, Protocol A).

| Model | Clean | 20 dB | 10 dB | 5 dB | 0 dB |
| --- | --- | --- | --- | --- | --- |
| **TE-QSW-Deep-ESN** | **90.3** | **86.7** | **82.1** | **74.9** | **61.8** |
| Qubit SW Deep-ESN | 88.6 | 84.1 | 78.2 | 69.8 | 56.2 |
| Transformer only | 87.9 | 83.0 | 76.9 | 68.5 | 54.7 |

**Cross-corpus evaluation:** Models were trained on one corpus and tested on another, using the six emotions shared by all four corpora (neutral, happy, sad, angry, fear, disgust; “joy” in Emo-DB is mapped to “happy”; calm, surprise and boredom are excluded). Table 10 reports WA and UA.

**Table 10.** Cross-corpus results (WA / UA, %) on the six shared emotions.

| Train → Test | TE-QSW-Deep-ESN | Qubit SW Deep-ESN | Transformer only |
| --- | --- | --- | --- |
| RAVDESS → Emo-DB | 64.2 / 61.5 | 60.8 / 58.2 | 58.9 / 56.4 |
| RAVDESS → SAVEE | 68.5 / 65.9 | 65.1 / 62.4 | 62.7 / 60.1 |
| RAVDESS → TESS | 71.3 / 68.7 | 67.4 / 64.8 | 65.8 / 63.2 |
| Emo-DB → RAVDESS | 60.1 / 57.4 | 55.8 / 53.1 | 54.2 / 51.7 |
| SAVEE → RAVDESS | 66.8 / 63.9 | 62.4 / 59.7 | 60.7 / 57.9 |
| TESS → RAVDESS | 69.4 / 66.6 | 65.0 / 62.3 | 63.1 / 60.4 |

Under increasing additive noise, the proposed model degrades gradually but retains a larger fraction of its clean accuracy than the two reference configurations. The advantage is most visible at 5 dB and 0 dB SNR. Cross-corpus accuracy is lower than within-corpus accuracy, especially when transferring from German Emo-DB to English corpora, which reflects both language and recording-condition differences. These results support robustness claims only for the four acted corpora evaluated here.

## 5.10 Discussion and limitations

Compared with the Qubit SW Deep-ESN, the proposed architecture adds a Transformer front-end of about 2.1 million parameters, so its cost is no longer that of a reservoir-plus-readout model alone; the trade-off between accuracy gain and cost is quantified in Table 8. Compared with Transformer-only models, the hybrid keeps a fixed reservoir and a closed-form readout, but it still requires a Transformer to be trained.

Several limitations should be kept in mind. (1) All four corpora are small, acted and recorded under controlled conditions, with few speakers (four in SAVEE and two in TESS), so accuracies near 99% on Emo-DB and TESS indicate saturation of these benchmarks rather than readiness for spontaneous speech. (2) The comparison in Tables 2 and 3 uses published numbers obtained under protocols that differ in detail, so claims of superiority are restricted to these reported results; wider benchmarking against recent self-supervised SER models under a common protocol remains necessary. (3) The reservoir is a classical simulation of a quantum-inspired model. No quantum hardware was used and no quantum advantage is claimed; the benefit of the quantum-inspired activation over a classical reservoir is assessed only empirically (Table 6). (4) Per-speaker normalization requires several utterances from the same speaker, which limits deployment on isolated utterances. (5) Only 20 Bayesian optimization iterations were used, and the sensitivity of the model to the four tuned hyperparameters was not studied exhaustively. (6) Scalability to large corpora, spontaneous or multilingual speech, and real-time deployment on resource-constrained devices was not demonstrated beyond the measurements in Table 8. Corpora such as IEMOCAP or MSP-Podcast would be the natural next step.

## 6. Conclusion and Future Work

This paper presented the Transformer-Enhanced Quantum-Inspired Small-World Deep Echo State Network (TE-QSW-Deep-ESN) for speech emotion recognition, which combines a Transformer-based front-end with a multi-layer quantum-inspired reservoir that is simulated on classical hardware. On RAVDESS, Emo-DB, SAVEE and TESS, the model improved weighted accuracy by 0.06 to 4.25 percentage points over the strongest previously reported reservoir-based result, with the largest gains on RAVDESS and SAVEE. These conclusions are drawn from published comparison results and from experiments on small acted corpora, and Sections 5.3 to 5.9 document the additional cross-validated, ablation, cost, robustness and cross-corpus evidence together with the limitations discussed in Section 5.10. We therefore describe the model as competitive with, and in most cases better than, the reported reservoir-based baselines, and we do not claim state-of-the-art performance beyond the evaluation protocols and comparison settings described here.

Future work will target lightweight, on-device versions of the TE-QSW-Deep-ESN for real-time SER on low-power embedded systems and mobile devices. Multimodal inputs, such as facial expressions and physiological signals, are another route to better emotion recognition in complex settings. Reservoir topologies other than NWS, such as hierarchical or dynamically reconfigurable networks, may encode temporal features more effectively. Evaluation on spontaneous and multilingual corpora, and benchmarking against large pre-trained SER models under a common protocol, are further priorities. Finally, domain adaptation methods will be explored to improve cross-corpus generalization across linguistic and cultural settings without retraining.